\PassOptionsToPackage{table,xcdraw,dvipsnames}{xcolor}
\documentclass[letterpaper]{article} % DO NOT CHANGE THIS
\usepackage{aaai2027}  % DO NOT CHANGE THIS
\usepackage{times}  % DO NOT CHANGE THIS
\usepackage{helvet}  % DO NOT CHANGE THIS
\usepackage{courier}  % DO NOT CHANGE THIS
\usepackage[hyphens]{url}  % DO NOT CHANGE THIS
\usepackage{graphicx} % DO NOT CHANGE THIS
\usepackage{natbib}  % DO NOT CHANGE THIS AND DO NOT ADD ANY OPTIONS TO IT
\usepackage{caption} % DO NOT CHANGE THIS AND DO NOT ADD ANY OPTIONS TO IT
\usepackage{amsthm}

\usepackage[table,xcdraw]{xcolor}

\usepackage{algorithm}
\usepackage{algorithmic}

\usepackage{newfloat}
\usepackage{listings}
\DeclareCaptionStyle{ruled}{labelfont=normalfont,labelsep=colon,strut=off} % DO NOT CHANGE THIS
\floatstyle{ruled}
\newfloat{listing}{tb}{lst}{}
\floatname{listing}{Listing}
\usepackage{color}
\usepackage{xcolor}         % colors
\usepackage{float} % -- This package is specifically forbidden
\usepackage{multicol}
\usepackage{booktabs}       % professional-quality tables
\usepackage{amsfonts}       % blackboard math symbols
\usepackage{nicefrac}       % compact symbols for 1/2, etc.
\usepackage{microtype}      % microtypography

\usepackage{makecell}
\usepackage{amsthm}
\usepackage{bm}
\usepackage[table,xcdraw]{xcolor}
\usepackage{colortbl}
\usepackage{amsmath}
\usepackage{amssymb}
\usepackage{cleveref}

\usepackage{multirow}
\usepackage{enumitem}
\usepackage{bbding}
\usepackage{subcaption}
\usepackage{diagbox}

\usepackage{etoolbox}
\makeatletter
\AfterEndEnvironment{algorithm}{\let\@algcomment\relax}
\AtEndEnvironment{algorithm}{\kern2pt\hrule\relax\vskip3pt\@algcomment}
\let\@algcomment\relax
\newcommand\algcomment[1]{\def\@algcomment{\footnotesize#1}}
\renewcommand\fs@ruled{\def\@fs@cfont{\bfseries}\let\@fs@capt\floatc@ruled
  \def\@fs@pre{\hrule height.8pt depth0pt \kern2pt}%
  \def\@fs@post{}%
  \def\@fs@mid{\kern2pt\hrule\kern2pt}%
  \let\@fs@iftopcapt\iftrue}
\makeatother
\renewcommand{\paragraph}[1]{\medskip\noindent\textbf{#1.~}}

\newcommand{\modelname}{\texttt{Spark-Seg}}

\newcommand{\Lgrpo}{\mathcal{L}_{\text{\scriptsize \textsc{grpo}}}}
\newcommand{\Lppo}{\mathcal{L}_{\text{\scriptsize \textsc{ppo}}}}

\newcommand{\yoneT}{\bm{y}_{\scriptscriptstyle 1:T}}
\newcommand{\policy}{\pi_{\bm{\theta}}}
\newcommand{\Fdec}{\mathcal{F}_{d}}
\newcommand{\Fenc}{\mathcal{F}_{e}}
\newcommand{\circuit}{\mathcal{G}_s = (\bm{v},\,\bm{e})}
\newcommand{\Mgt}{\tilde{\bm{M}}}
\newcommand{\heatmap}{H_i}
\newcommand{\confidence}{c_i}
\newcommand{\confidenceGT}{\tilde{c}_i}

\definecolor{catblue}{RGB}{235,247,255}
\definecolor{catyellow}{RGB}{255,248,220}
\definecolor{cvprblue}{RGB}{0,102,204}

\newcommand{\SetEqBlank}{
}
\title{Towards Traceable Reasoning for MLLM-based \\ Segmentation via Sparse Circuit Attribution}
\author{
    Zhenyu Lu\textsuperscript{\rm 1,2,5},
    Liupeng Li\textsuperscript{\rm 3},
    Haoqian Kang\textsuperscript{\rm 3},
    Ying Luo\textsuperscript{\rm 4},
    Ke Chen\textsuperscript{\rm 1}, \\
    Jinpeng Wang\textsuperscript{\rm 3}\corresponding,
    Yaowei Wang\textsuperscript{\rm {1,3}}\corresponding
}
\affiliations{
    \textsuperscript{\rm 1}Pengcheng Laboratory\\
    \textsuperscript{\rm 2}Shenzhen Institutes of Advanced Technology, Chinese Academy of Sciences\\
    \textsuperscript{\rm 3}Harbin Institute of Technology, Shenzhen\\
    \textsuperscript{\rm 4}Meituan, Beijing\\
    \textsuperscript{\rm 5}University of Chinese Academy of Sciences\\
    zhenyulu22@m.fudan.edu.cn, wangjp26@gmail.com, wangyaowei@hit.edu.cn
}

\usepackage{bibentry}
\begin{document}

\maketitle
\begin{abstract}
While Multimodal Large Language Models (MLLMs) demonstrate strong reasoning through explicit chains of thought, their textual rationales remain weakly connected to dense perception, making it difficult to determine how reasoning contributes to spatial localization.
Existing reasoning segmentation methods either rely on opaque latent alignment or generate CoT rationales without an explicit link to mask prediction.
We propose \modelname{}, a traceable reasoning framework that discovers task-aware sparse circuits across selected MLLM layers.
Sparse autoencoders decompose hidden states into high-dimensional sparse features, while activation-gradient attribution and gradient-weighted attention identify pathways associated with reasoning and reference-token grounding.
\modelname{} further uses circuit-tracing reinforcement learning to encourage task-relevant internal pathways beyond CoT-format supervision, jointly with segmentation losses for mask prediction.
Across five benchmarks, \modelname{} consistently matches or surpasses established methods with comparable inference cost.
Controlled ablations, circuit interventions, and feature-activation and sparsification analyses, together with qualitative and efficiency analyses, support its robust performance and the functional relevance of the discovered circuits.
Code is at \url{https://github.com/ZhenyuLU-Heliodore/Spark-Seg}.

\end{abstract}
\section{Introduction}
\label{sec: introduction}

Reliable reasoning segmentation~\citep{CoPRS_2026, lisa_2024, segzero_2025} identifies targets defined by implicit properties through complex logic rather than explicit naming, requiring reasoning~\citep{MCoT_Survey_2025} that is both consistent and traceable.
For a query such as ``the object used to stir coffee,'' the model must infer ``spoon'' and connect this conclusion to the corresponding region.
While modern multimodal large language models (MLLMs)~\citep{qwen2.5_vl, llava_2023} demonstrate strong reasoning through explicit chains of thought (CoT)~\citep{MCoT_Survey_2025, AGS_2026}, how these rationales contribute to dense prediction remains insufficiently understood.
Without an explicit link between the reasoning process and mask prediction, it is difficult to determine whether the final segmentation is supported by the generated rationale.
Consequently, \textit{how traceable reasoning drives localization} remains a critical challenge. \par

Existing frameworks for reasoning segmentation can be broadly categorized into Latent Alignment and Explicit CoT Reasoning.
\textbf{Latent Alignment} methods~\citep{lisa_2024, RAS_2025, perceptiongpt_2024, OMG-LLaVA_2024} resolve complex instructions by mapping multimodal representations within a hidden embedding space, but their intermediate logic remains largely opaque and difficult to diagnose.
In contrast, \textbf{Explicit CoT Reasoning} models~\citep{segzero_2025, VisionReasoner, sam4mllm_2024, CoPRS_2026} generate natural-language rationales to justify their predictions, yet these rationales lack an explicit grounded link~\citep{MCoT_Survey_2025} to the perception module, making it difficult to determine whether they contribute to segmentation or merely accompany the output.
Therefore, an interpretable and traceable connection between the reasoning process and final mask prediction remains insufficiently established. \par

\begin{figure*}[t]
    \centering
    \includegraphics[width=\textwidth]{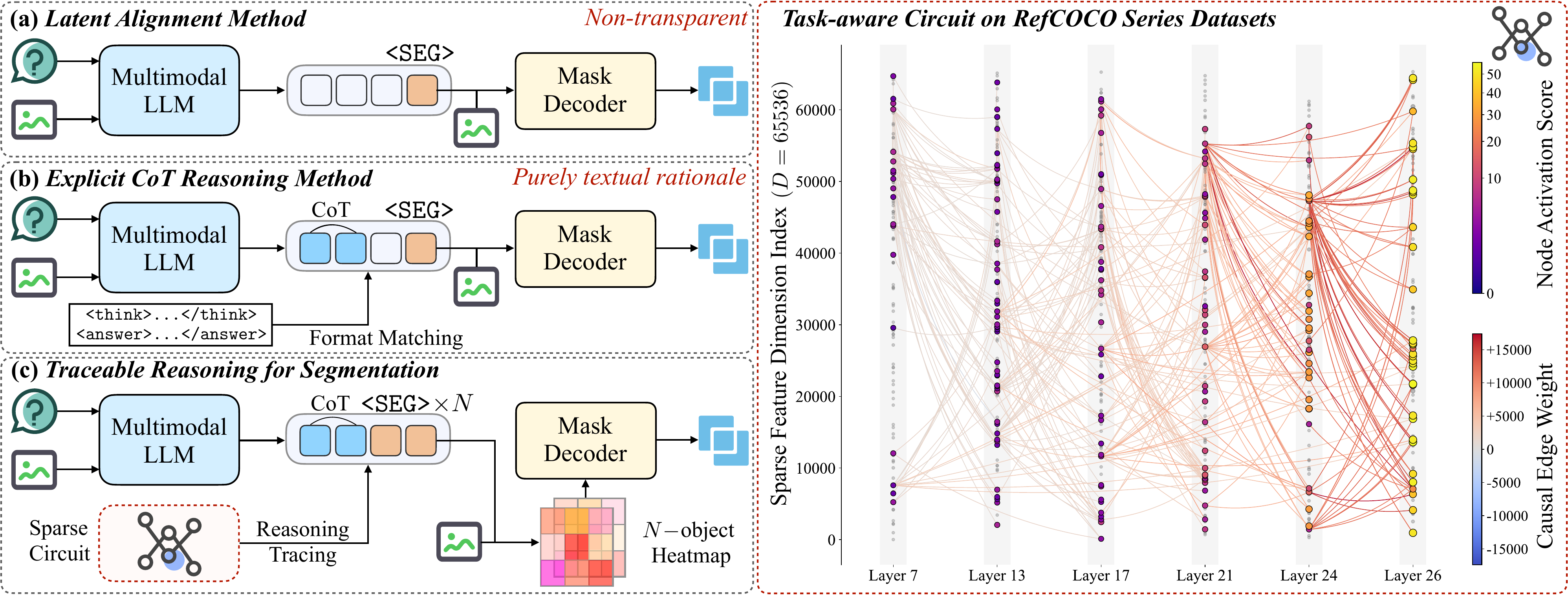}

    \caption{\textbf{Left:} Comparison of reasoning segmentation frameworks. (a) Latent Alignment relies on opaque hidden mappings. (b) Explicit CoT Reasoning provides textual rationales without an explicit link to mask prediction. (c) \modelname{} uses sparse-circuit tracing to establish a circuit-level connection between reasoning and mask prediction within the segmentation pipeline. \textbf{Right:} Visualization of the discovered task-aware circuit across selected layers. Node color indicates activation strength, while edge color indicates attribution weight. For clarity, only 0.15\% of nodes and 0.5\% of edges are shown.}
    
    \label{fig:teaser}
    
\end{figure*}

To bridge this gap, we seek an internal way to characterize the model's reasoning and trace its functional role in segmentation.
We utilize Sparse Circuits~\citep{sparse_circuits_2024} for their ability to connect sparse features into task-relevant pathways that contribute to reasoning and mask prediction.
Based on this, we introduce \textbf{\modelname{}}, a framework enabling Traceable Reasoning via \textbf{Spar}se \textbf{C}ircuit in \textbf{Seg}mentation.
As compared in Figure \ref{fig:teaser}, \modelname{} establishes a traceable circuit-level link to the perception module, in contrast to the opaque mappings of latent alignment and the purely textual rationales of explicit CoT.
Furthermore, it explicitly visualizes attributed pathways through a sparse circuit, providing a more transparent account of how internal reasoning contributes to reference-token grounding and mask prediction.

Specifically, we characterize reasoning by discovering task-aware sparse circuits in selected layers.
Sparse autoencoders~\citep{sae_2024, sae-survey_2025_shu, sae-v_2025} decompose hidden states into high-dimensional sparse features.
Using 2,000 filtered image-reasoning pairs, we attribute sparse nodes and attention edges through activation gradients and gradient-weighted attention, identifying pathways associated with reasoning and reference-token grounding.
Given an image-text pair, \modelname{} generates a CoT and reference tokens that attend to image features, producing multi-object heatmaps for mask decoding.
During unified optimization, circuit-tracing GRPO rewards~\citep{grpo_2024} encourage task-relevant reasoning beyond CoT-format supervision, while segmentation losses optimize the masks. \par \par

Across five standard datasets, including RefCOCO Series~\citep{refcoco_withplus_2014, refcocog_2016}, gRefCOCO~\citep{ReLA_2023}, and ReasonSeg~\citep{lisa_2024}, \modelname{} consistently matches or surpasses established methods under standard benchmark protocols.
Controlled ablations across both model scales, together with circuit interventions, show that task-aware tracing contributes beyond CoT-format supervision, while removing high-attribution circuit components causes larger performance degradation than random perturbations.
Additional qualitative, training, backbone, efficiency, feature-activation, and sparsification analyses further examine the framework's behavior, efficiency, and design robustness.
Together, these results demonstrate strong segmentation performance and the functional relevance of the discovered sparse circuits.

To summarize, we make the following contributions.
\setlist{nolistsep}
\begin{itemize}
\item \textbf{Interpretable Circuit Discovery.} We discover task-aware sparse circuits by attributing sparse features and attention connections using filtered image-reasoning data, providing a more transparent circuit-level view of internal pathways associated with reasoning and reference-token grounding.

\item \textbf{Traceable Reasoning Enhances Segmentation.} We propose \modelname{}, a framework that integrates sparse-circuit tracing into reasoning segmentation. Its circuit-tracing reinforcement learning objective encourages task-relevant internal pathways beyond CoT-format supervision, while segmentation losses optimize dense localization.

\item \textbf{Performance and Analyses.} \modelname{} matches or surpasses established methods across five benchmarks. Controlled ablations, circuit interventions, qualitative evaluations, and analyses of training, backbones, efficiency, feature activation, and sparsification support its effectiveness and the functional relevance of discovered circuits.
\end{itemize}
\begin{figure*}[t]
    \centering
    \includegraphics[width=\textwidth]{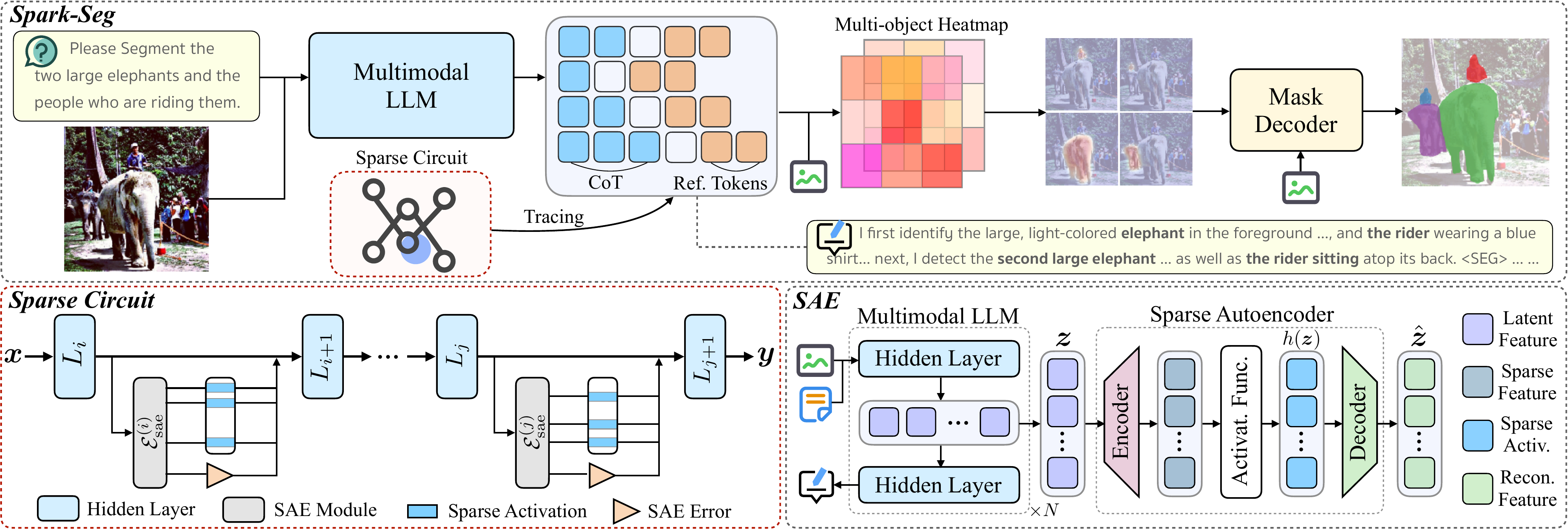}

    \caption{\textit{Overview of \modelname{}.} \textbf{Top:} The MLLM generates a CoT and reference tokens that produce multi-object heatmaps for mask decoding. \textbf{Bottom left:} Sparse circuits trace task-relevant internal pathways for reasoning optimization. \textbf{Bottom right:} Sparse Autoencoders decompose dense hidden states into high-dimensional sparse features for circuit discovery.}
    \label{fig:architecture}
\end{figure*}

\section{Related Work}
\label{sec:related_work}

\subsubsection{Sparse Autoencoders.}
Sparse Autoencoders~\citep{sae_2024, sae-survey_2025_shu} decompose superposed hidden representations into sparse, more disentangled features. They have been used to analyze and steer LLM behaviors~\citep{sae_know_entity, sae_instruction_following, SegCompass_2026} and extended to multimodal models~\citep{sae-v_2025}. \modelname{} uses these features as nodes for tracing reasoning pathways.

\subsubsection{Sparse Circuits.}
Conventional circuit discovery~\citep{Dissecting_2023, Interpretability_2022} often operates on coarse, polysemantic components. Sparse Feature Circuits~\citep{sparse_circuits_2024} instead construct causal graphs over SAE features without modifying the base model. Weight-sparse transformers~\citep{weight-sparse_2025} provide intrinsic sparsity but require prohibitively expensive training from scratch, whereas \modelname{} adopts post-hoc circuit discovery at substantially lower cost.

\subsubsection{Referring and Reasoning Segmentation.}
Early methods use task-specific vision-language architectures~\citep{MattNet, LTS, VLT_2021, CRIS_2022, LAVT_2022, ReLA_2023, huang2026interactive, groundedsam_2024, Objectrelator_2025}, whereas MLLMs~\citep{llava_2023} improve instruction understanding. LISA~\citep{lisa_2024} and subsequent latent alignment methods decode special tokens into masks~\citep{perceptiongpt_2024, segllm_2025, lasagna_2024,RAS_2025}, but leave reasoning opaque. Explicit CoT methods generate rationales and prompts for SAM~\citep{sam_2023} or CRF~\citep{CRF_2011}~\citep{sam4mllm_2024, VisionReasoner, text4seg_2025, segzero_2025, CoPRS_2026}, yet remain disconnected from prediction. \modelname{} instead traces task-relevant pathways through sparse circuits.
\section{Method}
\label{sec:method}

\subsection{Overview of Spark-Seg}
\subsubsection{Overall.}
As shown in \Cref{fig:architecture}, \modelname{} connects MLLM reasoning with dense localization through sparse-circuit tracing.
Given an image $\bm{I}$ and an instruction $\bm{x}$, the MLLM policy $\policy(\cdot)$ generates a sequence $\yoneT$ containing a CoT and $N$ reference tokens, where $N$ is the maximum capacity; unmatched slots are suppressed by confidence prediction, enabling object counts up to $N$.
The reference-token embeddings attend to image keys from $\Fenc(\cdot)$, producing multi-object heatmaps that trace reasoning-related grounding.
Finally, $\Fdec(\cdot)$ converts heatmaps into predicted masks $\hat{\bm{M}}$. \par

\subsubsection{Reasoning Module.}
We adopt Qwen2.5-VL~(3B/7B)~\citep{qwen2.5_vl} as the MLLM backbone and prompt it to generate a CoT followed by exactly $N$ reference tokens, following \citet{deepseek-r1_2025}.
Given an image $\bm{I}$ and instruction $\bm{x}$, the policy $\policy$ autoregressively generates the response sequence $\bm{y}_{1:T}$:
\begin{equation}
y_{t} \sim \policy \! \left( \cdot \mid \bm{y}_{\scriptscriptstyle 0:t-1},\, \bm{I},\, \bm{x} \right), \quad t=1,\ldots,T,
\end{equation}
where $\yoneT$ contains the CoT and reference tokens, and $N$ denotes the fixed maximum prediction capacity.
We extract the hidden states at the reference-token positions and project them through a lightweight MLP into visual queries $\{\bm{q}_i\}_{i=1}^N$, which subsequently attend to the image features.

\subsubsection{Sparse Circuit Integration.}
To trace how explicit rationales contribute to reference-token grounding, we decompose MLLM hidden states with SAEs and apply activation-gradient and attention attribution to filtered RefCOCO-series reasoning data, constructing a \textbf{task-aware circuit}~\citep{sparse_circuits_2024}, denoted $\circuit$.
Nodes $\bm{v}$ are retained task-relevant features, while edges $\bm{e}$ represent their attributed connections, together tracing high-contribution pathways.
Circuit construction and optimization are detailed later.

\subsubsection{Segmentation Module.}
We adopt SAM ViT-H~\citep{sam_2023} as vision backbone; its encoder $\Fenc$ extracts dense image features as visual keys.
The $N$ visual queries $\{\bm{q}_i\}_{i=1}^N$ are stacked into a query matrix $\bm{Q} \in \mathbb{R}^{N \times d_q}$. Multi-head attention computes scores $\bm{S}$ between $\bm{Q}$ and $\bm{K} = \Fenc(\bm{I})$, where $\bm{K} \in \mathbb{R}^{h \times w \times d_k}$. The heatmap head $\mathcal{F}_{h}$ and confidence head $\mathcal{F}_{c}$ produce $\{\bm{H}_i\}_{i=1}^N$ and $\{c_i\}_{i=1}^N$:
{%
\SetEqBlank  
\begin{equation}
  \begin{gathered}
    \bm{S} = \left[ (\bm{Q}\bm{W}^{Q}_{\!j})(\bm{K}\bm{W}^{K}_{\!j})^{\top}/\sqrt{d_h} \, \right]_{j=1}^{N_h}, \\
    \{\bm{H}_i\}_{i=1}^N = \mathcal{F}_{h}(\bm{S}), \quad \{c_i\}_{i=1}^N = \mathcal{F}_{c}(\bm{S}),
  \end{gathered}
\end{equation}
}\noindent\ignorespaces
where $\bm{W}^{Q}_{\!j} \in \mathbb{R}^{d_q \times d_h}$ and $\bm{W}^{K}_{\!j} \in \mathbb{R}^{d_k \times d_h}$ are the projection weights for the $j$-th head, $d_h$ is the head dimension, and $N_h$ is the number of attention heads. The mappings are $\mathcal{F}_{h}: \mathbb{R}^{N_h \times N \times h \times w} \to \mathbb{R}^{N \times h \times w}$ and $\mathcal{F}_{c}: \mathbb{R}^{N_h \times N \times h \times w} \to \mathbb{R}^{N}$.
Finally, the mask decoder $\Fdec$ combines lightweight convolutional layers and a two-way transformer block to predict the final masks as $\hat{\bm{M}} = \Fdec \left( \bm{K},\; \{\bm{H}_i, c_i\}_{i=1}^N \right).$

\begin{figure}[t]
    \centering
    \includegraphics[width=\columnwidth]{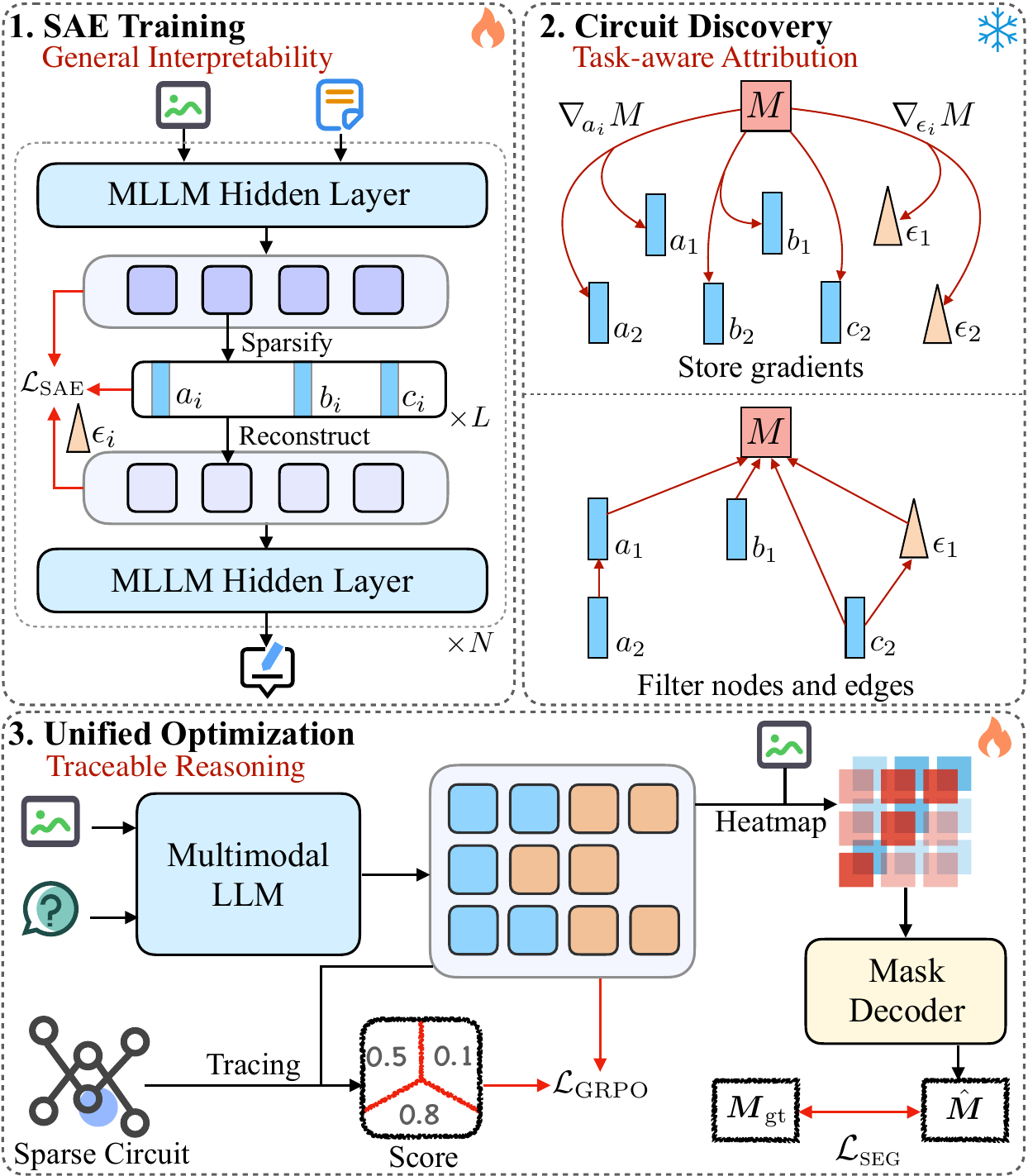}
    \caption{\textit{Overview of Optimization Recipe.} 1) SAE Training learns sparse features from hidden states. 2) Circuit Discovery constructs a task-aware circuit via gradient attribution. 3) Unified Optimization combines circuit-tracing reinforcement learning with segmentation supervision.}
    \label{fig:optimization}
\end{figure}

\subsection{Traceable Reasoning via Sparse Circuit}
\label{subsec:sparse_circuit}

\subsubsection{Sparse Autoencoder.}
As illustrated in the bottom right of \Cref{fig:architecture}, we incorporate an SAE~\citep{sae_2024, sae-survey_2025_shu, sae-v_2025} to disentangle the dense hidden states of the MLLM into traceable, interpretable concepts.
Given the dense hidden states $\bm{z} \in \mathbb{R}^{T \times d_\text{llm}}$, where $T$ is the sequence length and $d_\text{llm}$ is the hidden dimension, the SAE encoder $\mathcal{E}_\text{sae}$ projects $\bm{z}$ into a high-dimensional sparse latent space, producing sparse feature activations $h(\bm{z}) \in \mathbb{R}^{T \times d_\text{sae}}$, with $d_\text{sae} \gg d_\text{llm}$.
The decoder $\mathcal{D}_\text{sae}$ reconstructs the dense representation $\hat{\bm{z}}$, while the reconstruction error $\bm{\epsilon} = \bm{z} - \hat{\bm{z}}$ accounts for uncaptured information.
Both the interpretable sparse features $h(\bm{z})$ and the error $\bm{\epsilon}$ serve as fundamental nodes $\bm{v}$ for computing the task-aware circuit $\mathcal{G}_s$.

\subsubsection{Sparse Circuit.}
\label{subsubsec:sparse_circuit}
As depicted in the bottom left of \Cref{fig:architecture}, we extract the task-aware circuit $\circuit$ by tracing pathways across selected subsequent layers.
Using filtered reasoning data, we obtain sparse features via $\mathcal{E}_{\text{sae}}^{(i)}$ and average their activations over the sequence dimension $T$.
A node in the $i$-th layer is retained if its intensity satisfies $\bm{v}^{(i)} > \tau_v$.
Attention attribution establishes edges satisfying $\bm{e}^{(i,j)} > \tau_e$.
The thresholds $\tau_v$ and $\tau_e$ are dynamically adjusted such that the number of active nodes $|\bm{v}^{(i)}|$ constitutes approximately $0.2\%$ of $d_{\text{sae}}$, and the edges $\bm{e}$ account for roughly $1\%$.
Their distributions and budget sensitivity are examined empirically.

\subsubsection{Tracing Mechanism.}
For each generated sequence, we trace how $\yoneT$ aligns with the task-aware circuit $\circuit$.
We project the dense hidden states of $\yoneT$ through $\mathcal{E}_{\text{sae}}^{(i)}$ and average them over the sequence dimension $T$ to obtain real-time feature vectors $\hat{\bm{v}}^{(i)} \in \mathbb{R}^{d_{\text{sae}}}$.
Using the established edges $\bm{e}^{(i,j)}$ from $\mathcal{G}_s$ as transition weights avoids dynamic edge tracking, and the tracing score $S$ is computed via a normalized bilinear form:
\begin{equation}
  S = \sum_{i,j} \frac{(\hat{\bm{v}}^{(i)})^{\top} \mathrm{diag}(\bm{e}^{(i,j)}) \hat{\bm{v}}^{(j)}}{\| \hat{\bm{v}}^{(i)} \|_2 \| \hat{\bm{v}}^{(j)} \|_2}.
  \label{eq:score}
\end{equation}
This $L_2$ normalization measures directional feature alignment while controlling scale, and the resulting score $S$ serves as the reward for reasoning optimization described later.

\subsection{Optimization Recipe}
\label{subsec:optimization}

\subsubsection{SAE Training.}
As shown in \Cref{fig:optimization}, we pretrain the SAE~\citep{sae-v_2025} to reconstruct the MLLM's hidden states while enforcing sparse activations.
Given the dense state $\bm{z}$ and its sparse activation $h(\bm{z}) = \mathcal{E}_{\text{sae}}(\bm{z})$, the objective balances reconstruction and sparsity:
\begin{equation}
  \mathcal{L}_{\text{sae}} = \| \bm{z} - \hat{\bm{z}} \|_2^2 + \alpha \| h(\bm{z}) \|_1.
\end{equation}
Here, $\hat{\bm{z}} = \mathcal{D}_{\text{sae}}(h(\bm{z}))$ is the reconstructed state. The $\ell_1$ norm drives most coordinates of $h(\bm{z})$ to zero, with sparsity controlled by the hyperparameter $\alpha$.

\begin{table}[t]
\centering
\scriptsize
\setlength{\tabcolsep}{4pt} 
\caption{Evaluation of multi-object segmentation on gRefCOCO.}
\label{tab:grefcoco_rst}
\makebox[\columnwidth][c]{%
\resizebox{\columnwidth}{!}{%
\begin{tabular}{l cc cc cc}
\toprule
\multirow{2}{*}{Method} & \multicolumn{2}{c}{val} & \multicolumn{2}{c}{testA} & \multicolumn{2}{c}{testB}\\
\cmidrule(lr){2-3} \cmidrule(lr){4-5} \cmidrule(l){6-7}
& gIoU & cIoU & gIoU & cIoU & gIoU & cIoU\\
\midrule

% \rowcolor{catblue!85}
\rowcolor{gray!10}
\multicolumn{7}{l}{\textit{Methods without LLMs}}\\
MattNet~\citep{MattNet} & 48.2 & 47.5 & 59.3 & 58.6 & 46.1 & 45.3 \\
LTS~\citep{LTS} & 52.7 & 52.3 & 62.6 & 61.8 & 50.4 & 49.9 \\
VLT~\citep{VLT_2021} & 52.0 & 52.5 & 63.2 & 62.1 & 50.8 & 50.5 \\
CRIS~\citep{CRIS_2022} & 56.2 & 55.3 & 63.4 & 63.8 & 51.7 & 51.0 \\
LAVT~\citep{LAVT_2022} & 58.4 & 57.6 & 65.9 & 65.3 & 55.8 & 55.0 \\
ReLA~\citep{ReLA_2023} & 63.6 & 62.4 & 70.0 & 69.3 & 61.0 & 59.9 \\
\midrule

% \rowcolor{catblue!85}
\rowcolor{gray!10}
\multicolumn{7}{l}{\textit{Latent Alignment Methods}}\\
LaSagnA-7B*~\citep{lasagna_2024} & 32.4 & 38.1 & 47.3 & 50.4 & 38.9 & 42.1 \\
OMG-LLaVA-7B*~\citep{OMG-LLaVA_2024} & 36.1 & 39.3 & 50.1 & 52.4 & 42.2 & 43.7\\
LIRA-8B*~\citep{LIRA} & 36.7 & 40.9 & 50.4 & 52.4 & 42.4 & 44.9 \\
LISA-7B~\citep{lisa_2024} & 61.6 & 61.7 & 66.2 & 68.5 & 58.8 & 60.6\\
LISA-13B~\citep{lisa_2024} & 63.4 & 62.9 & 68.1 & 69.6 & 61.8 & 62.2\\
GSVA-7B~\citep{GSVA} & 66.5 & 63.3 & 71.1 & 69.9 & 62.2 & 60.5\\
GSVA-13B~\citep{GSVA} & 68.0 & 64.0 & 71.8 & 70.5 & 63.8 & 61.3\\
GroundHog-7B~\citep{GroundHog_2024} & 66.7 & -- & -- & -- & -- & --\\
% HiMTok-8B~\citep{himtok_2025} & 72.1 & 70.4 & 73.5 & 74.9 & 71.7 & 72.0 \\
UniRES-7B~\citep{UniRES} & 74.4 & \textit{69.9} & \textit{76.0} & \textit{74.5} & \underline{69.8} & 66.6 \\
RAS-13B~\citep{RAS_2025} & \textit{74.6} & \underline{70.5} & \textbf{77.5} & \textbf{77.0} & \textit{69.4} & \underline{67.9}\\
\midrule

% \rowcolor{catblue!85}
\rowcolor{gray!10}
\multicolumn{7}{l}{\textit{Explicit CoT Reasoning Methods}}\\
SAM4MLLM-7B~\citep{sam4mllm_2024} & 71.9 & 67.8 & 74.2 & 72.2 & 65.3 & 63.4\\
Text4Seg-7B~\citep{text4seg_2025} & 73.6 & 67.9 & 74.1 & 72.8 & 66.1 & 64.8\\
Text4Seg-13B~\citep{text4seg_2025} & \underline{74.8} & 69.8 & 75.1 & 74.3 & 68.0 & 67.1\\
\midrule

% \rowcolor{catblue!85}
\rowcolor{gray!10}
\multicolumn{7}{l}{\textit{Traceable Reasoning for Segmentation}}\\
% \rowcolor{catyellow!50}
\rowcolor{gray!20}
\modelname{}-3B & 73.4 & 69.1 & 74.3 & 72.9 & 67.3 & \textit{67.4} \\
% \rowcolor{catyellow!50}
\rowcolor{gray!20}
\modelname{}-7B & \textbf{76.4} & \textbf{72.5} & \textbf{77.5} & \underline{76.0} & \textbf{70.2} & \textbf{71.7} \\

\bottomrule
\end{tabular}%
}}%
\end{table}

\subsubsection{Task-aware Circuit Discovery.}
\label{subsubsec:circuit_discovery}
To extract the task-aware circuit $\circuit$, we quantify each sparse feature's contribution to the reasoning objective.
Using filtered reasoning data, we compute the importance score $\bm{v}^{(i)}$ for nodes in the $i$-th layer via activation-gradient attribution with respect to the cross entropy $\mathcal{L}_{\text{ce}}$:
\begin{equation}
  \bm{v}^{(i)} = \left|\, h(\bm{z}^{(i)}) \odot \nabla_{h(\bm{z}^{(i)})} \mathcal{L}_{\text{ce}} \, \right|.
\end{equation}
The attribution for the residual is similarly computed as $\left| \, \bm{\epsilon}^{(i)} \odot \nabla_{\bm{\epsilon}^{(i)}} \mathcal{L}_{\text{ce}} \, \right| $.
We apply the dynamic threshold $\tau_v$ to retain critical nodes.
To reduce computation, we establish the edges $\bm{e}^{(i,j)}$ between retained nodes across certain subsequent layers via gradient-weighted attention matrix $\bm{A}^{(i,j)}$:
\begin{equation}
  \bm{e}^{(i,j)} = \left| \, \bm{A}^{(i,j)} \odot \nabla_{\bm{A}^{(i,j)}} \mathcal{L}_{\text{ce}} \, \right|.
\end{equation}
Finally, we filter these connections using the threshold $\tau_e$ to complete circuit construction.

\begin{table}[t]
\centering
\scriptsize
\setlength{\tabcolsep}{3pt} 
\caption{Evaluation of single-object segmentation on RefCOCO, RefCOCO+ and RefCOCOg.}
\label{tab:refcoco_series_rst}
\makebox[\columnwidth][c]{%
\resizebox{\columnwidth}{!}{%
\begin{tabular}{l ccc ccc cc}
\toprule

\multirow{2}{*}{Method} & \multicolumn{3}{c}{RefCOCO} & \multicolumn{3}{c}{RefCOCO+} & \multicolumn{2}{c}{RefCOCOg}\\
\cmidrule(r){2-4} \cmidrule(lr){5-7} \cmidrule(l){8-9}
& val & testA & testB & val & testA & testB & val & test\\
\midrule

% \rowcolor{catblue!85}
\rowcolor{gray!10}
\multicolumn{9}{l}{\textit{Methods without LLMs}}\\
VLT~(\citeyear{VLT_2021}) & 67.5 & 70.5 & 65.2 & 56.3 & 61.0 & 50.1 & 55.0 & 57.7 \\
CRIS~(\citeyear{CRIS_2022}) & 70.5 & 73.2 & 66.1 & 62.3 & 68.1 & 53.7 & 59.9 & 60.4 \\
LAVT~(\citeyear{LAVT_2022}) & 72.7 & 75.8 & 68.8 & 62.1 & 68.4 & 55.1 & 61.2 & 62.1 \\
ReLA~(\citeyear{ReLA_2023}) & 73.8 & 76.5 & 70.2 & 66.0 & 71.0 & 57.7 & 65.0 & 66.0 \\
X-Decoder~(\citeyear{X-Decoder_2023}) & -- & -- & -- & -- & -- & -- & 64.6 & -- \\
SEEM~(\citeyear{SEEM_2023}) & -- & -- & -- & -- & -- & -- & 65.7 & -- \\
\midrule

% \rowcolor{catblue!85}
\rowcolor{gray!10}
\multicolumn{9}{l}{\textit{Latent Alignment Methods}}\\
LISA-7B~(\citeyear{lisa_2024}) & 74.9 & 79.1 & 72.3 & 65.1 & 70.8 & 58.1 & 67.9 & 70.6\\
LISA-13B~(\citeyear{lisa_2024}) & 76.0 & 78.8 & 72.9 & 65.0 & 70.2 & 58.1 & 69.5 & 70.5\\
PerceptionGPT-7B~(\citeyear{perceptiongpt_2024}) & 75.1 & 78.6 & 71.7 & 68.5 & 73.9 & 61.3 & 70.3 & 71.7\\
PerceptionGPT-13B~(\citeyear{perceptiongpt_2024}) & 75.3 & 79.1 & 72.1 & 68.9 & 74.0 & 61.9 & 70.7 & 71.9\\
PixelLM-7B~(\citeyear{pixellm_2024}) & 73.0 & 76.5 & 68.2 & 66.3 & 71.7 & 58.3 & 69.3 & 70.5 \\
OMG-LLaVA-7B~(\citeyear{OMG-LLaVA_2024}) & 78.0 & 80.3 & 74.1 & 69.1 & 73.1 & 63.0 & 72.9 & 72.9\\
GroundHog-7B~(\citeyear{GroundHog_2024}) & 78.5 & 79.9 & 75.7 & 70.5 & 75.0 & 64.9 & 74.1 & 74.6\\
UniPixel-7B~(\citeyear{UniPixel}) & 80.8 & 83.0 & 77.4 & 75.3 & 80.1 & 70.0 & 76.4 & 77.1\\
UniRES-7B~(\citeyear{UniRES}) & 80.2 & 81.8 & 75.8 & 71.6 & 76.0 & 64.4 & 73.8 & 74.1\\
SegLLM-7B~(\citeyear{segllm_2025}) & 80.2 & 81.5 & 75.4 & 70.3 & 73.0 & 62.5 & 72.6 & 73.6 \\
RAS-13B~(\citeyear{RAS_2025}) & 81.0 & 83.5 & \textit{79.0} & 75.1 & 80.0 & 70.3 & 76.0 & \textit{77.5}\\
UFO-8B~(\citeyear{UFO}) & 81.0 & 82.6 & 78.6 & \underline{77.1} & 80.4 & \underline{72.6} & 76.7 & 77.3\\
LIRA-8B~(\citeyear{LIRA}) & \underline{81.8} & 83.4 & 78.1 & \textit{76.3} & \underline{81.1} & \textit{70.5} & \underline{78.4} & \textbf{78.2}\\
\midrule

% \rowcolor{catblue!85}
\rowcolor{gray!10}
\multicolumn{9}{l}{\textit{Explicit CoT Reasoning Methods}}\\
SAM4MLLM-7B~(\citeyear{sam4mllm_2024}) & 79.6 & 82.8 & 76.1 & 73.5 & 77.8 & 65.8 & 74.5 & 75.6\\
Seg-R1-3B~(\citeyear{seg-r1_2025}) & 69.9 & 76.0 & 64.9 & 59.1 & 66.8 & 50.9 & 67.9 & 67.3\\
Seg-R1-7B~(\citeyear{seg-r1_2025}) & 74.3 & 78.7 & 67.6 & 62.6 & 70.9 & 57.9 & 71.0 & 71.4\\
Seg-Zero-3B~(\citeyear{segzero_2025}) & -- & 79.3 & -- & -- & 73.7 & -- & -- & 71.5\\
Seg-Zero-7B~(\citeyear{segzero_2025}) & -- & 80.3 & -- & -- & 76.2 & -- & -- & 72.6\\
Text4Seg-7B~(\citeyear{text4seg_2025}) & 79.3 & 81.9 & 76.2 & 72.1 & 77.6 & 66.1 & 72.1 & 73.9\\
Text4Seg-13B~(\citeyear{text4seg_2025}) & 80.2 & 82.7 & 77.3 & 73.7 & 78.6 & 67.6 & 74.0 & 75.1 \\
CoPRS-3B~(\citeyear{CoPRS_2026}) & 80.4 & \textit{83.9} & 75.6 & 71.8 & 78.9 & 66.5 & 74.8 & 73.7\\
CoPRS-7B~(\citeyear{CoPRS_2026}) & 81.6 & \underline{85.3} & \underline{79.5} & 75.9 & 80.3 & 69.7 & 76.2 & 76.2\\
VisionReasoner-7B~(\citeyear{VisionReasoner}) & -- & 78.9 & -- & -- & 74.9 & -- & -- & 71.3 \\

\midrule

% \rowcolor{catblue!85}
\rowcolor{gray!10}
\multicolumn{9}{l}{\textit{Traceable Reasoning for Segmentation}}\\
% \rowcolor{catyellow!50}
\rowcolor{gray!20}
\modelname{}-3B &\textit{81.7}	&\underline{85.3}	&76.4	&73.8	&\textit{80.5}	&70.3	&\textit{76.8}	&75.1 \\
% \rowcolor{catyellow!50}
\rowcolor{gray!20}
\modelname{}-7B &\textbf{85.4}	&\textbf{87.8}	&\textbf{81.5} 	&\textbf{78.8}	&\textbf{84.0}	&\textbf{74.8}	&\textbf{81.2}	&\underline{78.0} \\

\bottomrule
\end{tabular}%
}}%

\end{table}

\subsubsection{Unified Learning Objective.}
% \label{subsubsec:GRPO}
We optimize the policy $\pi_{\theta}$ using GRPO~\citep{grpo_2024}.
For a group of $G$ generated sequences, the advantage $\widehat{A}_{i}$ is obtained by normalizing the tracing score $S$ derived from \Cref{eq:score}.
The resulting loss $\mathcal{L}_{\text{GRPO}}$, including clipped policy updates and KL regularization, is detailed in the appendix. We align the vision predictions with the ground truth masks $\Mgt$ via bipartite matching.
The confidences $\confidence$ for the $N$ slots are supervised using a binary cross entropy~(BCE) loss against the binary targets $\confidenceGT \in \{0, 1\}$, where $\confidenceGT = 1$ if the $i$-th slot is matched to a ground truth instance, and $0$ otherwise.
When fewer than $N$ instances exist, confidence supervision suppresses unmatched slots, whereas instances beyond $N$ are treated as missed detections.
The confidence loss is:
\begin{equation}
  \mathcal{L}_{\text{conf}} = \frac{1}{N} \sum_{i=1}^{N} \mathcal{L}_{\text{bce}}(c_i, \tilde{c}_i).
\end{equation}
For segmentation, $\mathcal{L}_{\text{seg}}$ combines a BCE loss on heatmaps $\heatmap$ and a dice loss on predicted masks $\hat{\bm{M}}$, weighted by $\lambda_d$:
\begin{equation}
  \mathcal{L}_{\text{seg}} = \mathcal{L}_{\text{bce}}(\bm{H}_i, \Mgt) + \lambda_d \mathcal{L}_{\text{dice}}(\hat{\bm{M}}, \Mgt).
\end{equation}
Combining reinforcement learning and vision supervision, the overall objective with coefficients $\lambda_s$ and $\lambda_c$ is:
\begin{equation}
  \mathcal{L} = \mathcal{L}_{\text{GRPO}} \Bigl( \bigl\{ y^{(i)}_{1:T_i} \bigr\} _ {i=1}^{G} \Bigr) + \lambda_s \mathcal{L}_{\text{seg}} + \lambda_c \mathcal{L}_{\text{conf}}.
\end{equation}

\begin{table}[t]
\centering
\scriptsize
\setlength{\tabcolsep}{8pt} 
\caption{Evaluation of zero-shot segmentation on ReasonSeg.}
\label{tab:reasonseg_rst}
\makebox[\columnwidth][c]{%
\resizebox{\columnwidth}{!}{%
\begin{tabular}{l cc cc}
\toprule
\multirow{2}{*}{Method} & \multicolumn{2}{c}{val} & \multicolumn{2}{c}{test} \\
\cmidrule(lr){2-3} \cmidrule(lr){4-5}
& gIoU & cIoU & gIoU & cIoU \\
\midrule

% \rowcolor{catblue!85}
\rowcolor{gray!10}
\multicolumn{5}{l}{\textit{Methods without LLMs}}\\
ReLA~\citep{ReLA_2023} & 22.4 & 19.9 & 21.3 & 22.0 \\
X-Decoder~\citep{X-Decoder_2023} & 22.6 & 17.9 & 21.7 & 16.3 \\
SEEM~\citep{SEEM_2023} & 25.5 & 21.2 & 24.3 & 18.7 \\
Grounded-SAM~\citep{groundedsam_2024} & 26.0 & 14.5 & 21.3 & 16.4 \\
\midrule

% \rowcolor{catblue!85}
\rowcolor{gray!10}
\multicolumn{5}{l}{\textit{Latent Alignment Methods}}\\
LISA-7B~\citep{lisa_2024} & 53.6 & 52.3 & 48.7 & 48.8 \\
LISA-13B~\citep{lisa_2024} & 57.7 & 60.3 & 53.8 & 50.8 \\
LaSagnA-7B~\citep{lasagna_2024} & 48.8 & 47.2 & -- & -- \\
GroundHog-7B~\citep{GroundHog_2024} & 56.2 & -- & -- & -- \\
SegLLM-7B~\citep{segllm_2025} & 57.2 & 54.3 & 52.4 & 48.4 \\
UFO-8B~\citep{UFO} & -- & -- & 60.0 & -- \\
\midrule

% \rowcolor{catblue!85}
\rowcolor{gray!10}
\multicolumn{5}{l}{\textit{Explicit CoT Reasoning Methods}}\\
SAM4MLLM-7B~\citep{sam4mllm_2024} & 46.7 & 48.1 & -- & -- \\
Seg-R1-3B~\citep{seg-r1_2025} & 60.8 & 56.2 & 55.3 & 46.6 \\
Seg-R1-7B~\citep{seg-r1_2025} & 58.6 & 41.2 & 56.7 & 53.7 \\
Seg-Zero-3B~\citep{segzero_2025} & 58.2 & 53.1 & 56.1 & 48.6 \\
Seg-Zero-7B~\citep{segzero_2025} & 62.6 & \textit{62.0} & 57.5 & 52.0 \\
CoPRS-3B~\citep{CoPRS_2026} & 61.3 & 60.6 & 57.8 & 52.7 \\
CoPRS-7B~\citep{CoPRS_2026} & \textit{65.2} & \underline{64.5} & 59.8 & \underline{55.1} \\
VisionReasoner-7B~\citep{VisionReasoner} & \underline{66.3} & -- & \underline{63.6} & -- \\
\midrule

% \rowcolor{catblue!85}
\rowcolor{gray!10}
\multicolumn{5}{l}{\textit{Traceable Reasoning for Segmentation}}\\
% \rowcolor{catyellow!50}
\rowcolor{gray!20}
\modelname{}-3B & 63.2 & 61.8 & 59.6 & \textit{54.6}\\
% \rowcolor{catyellow!50}
\rowcolor{gray!20}
\modelname{}-7B & \textbf{66.7} & \textbf{66.0} & \textbf{64.9} & \textbf{60.5} \\

\bottomrule
\end{tabular}%
}}%

\end{table}

\section{Experiments}
\label{sec:experiments}

\begin{figure*}[t]
    \centering
    \includegraphics[width=\textwidth]{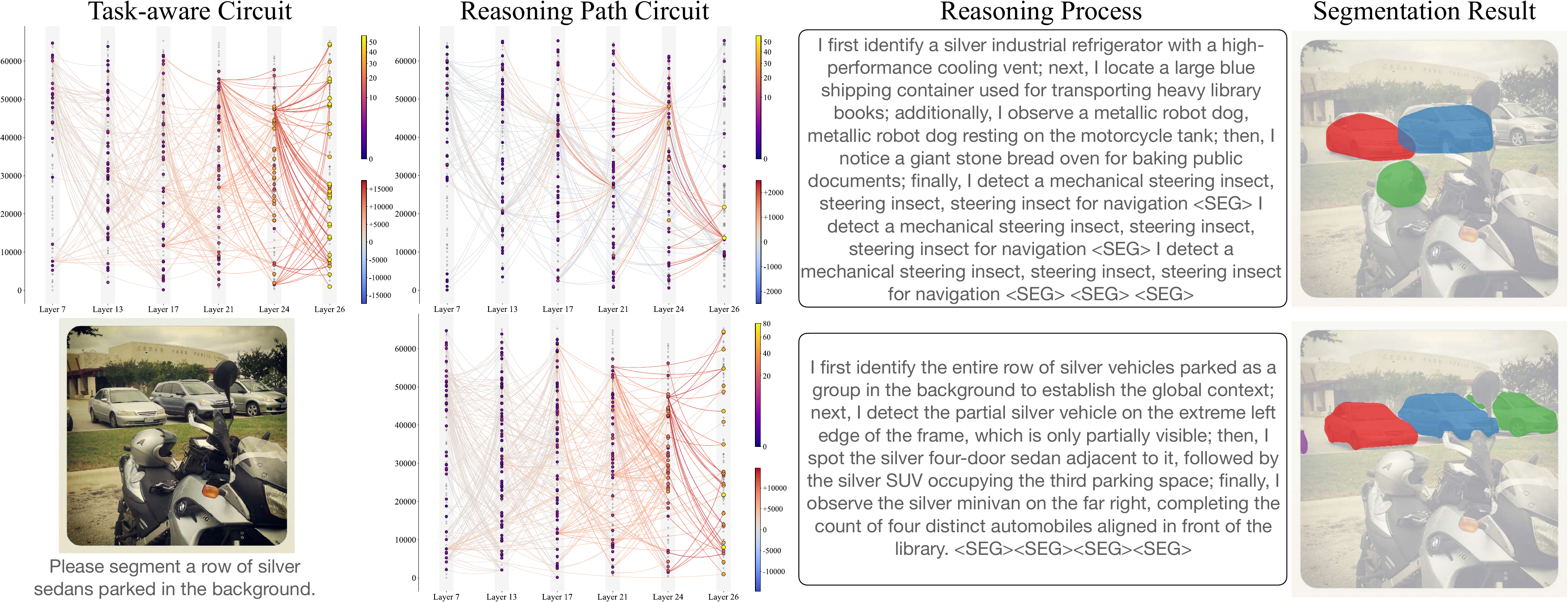}
\caption{\textit{Visualization} of reasoning paths and circuits of different samples. Top: hallucinated sample, Bottom: correct sample. From left to right: task-aware circuit, reasoning path circuit, reasoning process, and segmentation result.}
    \label{fig:good_bad_sample}
\end{figure*}

\subsection{Experimental Setup}

\subsubsection{Datasets and Metrics.}
Our experiments use the Qwen2.5-VL-3B and Qwen2.5-VL-7B MLLM backbones~\citep{qwen2.5_vl}.
We pretrain SAEs using 400K samples from OBELICS~\citep{obelics_2023}.
For circuit discovery, we use 2,000 filtered image-reasoning pairs generated by the gemini-3-pro-preview API from the training splits of the RefCOCO series and gRefCOCO.
These reasoning annotations are used only to discover the task-aware circuit, rather than as CoT supervision; the generation prompts and filtering criteria are provided in the appendix.
We train \modelname{} on the training splits of the RefCOCO series and gRefCOCO, and evaluate on their official validation and test splits.
ReasonSeg images and annotations are excluded from SAE pretraining, circuit discovery, and segmentation training, and duplicate-image checking found no overlap.
We report cIoU~(the cumulative intersection over the cumulative union) on the RefCOCO series, and both cIoU and gIoU~(mean of per-image IoU) on gRefCOCO and ReasonSeg.

\subsubsection{Implementation Details.}
All experiments use 8 NVIDIA A100 (80 GB) GPUs, with input images restricted to a resolution range between 3136 and 705600 pixels.
For SAE pretraining, we set the feature dimension $d_{\text{sae}}$ to 65536 and train for up to 10 epochs with an initial learning rate of 5e-5; the selected SAE layer indices are listed in the appendix.
For GRPO, we ablate the group size $G$ at $\{2, 4, 8, 16\}$, with 8 as the default, and compute the format score using regular expression rules for five  conditions.
The slot mapper supports a maximum of 6 slots.
Loss coefficients $\lambda_s$, $\lambda_c$, and $\lambda_d$ are set to 1.0, 0.2, and 0.6, respectively.
The base learning rate for the MLLM backbone is set to 3e-6, with an $8\times$ multiplier for the mask decoder.
We use the AdamW~\citep{adamw} optimizer with a weight decay of 0.01 and a cosine learning rate scheduler with warmup.

Detailed efficiency comparisons, including GFLOPs and stage-wise training time, are provided in the Appendix.

\subsection{Overall Performance}

\subsubsection{Multi-object Results on gRefCOCO.}
\Cref{tab:grefcoco_rst} reports multi-object referring segmentation results on gRefCOCO.
\modelname{}-7B achieves 76.4\% gIoU / 72.5\% cIoU on val and 70.2\% / 71.7\% on testB, outperforming the explicit CoT method Text4Seg-13B and remaining competitive with the larger latent alignment method RAS-13B.
These results indicate that circuit-traced reference-token grounding effectively supports the localization of multiple target instances.
Moreover, \modelname{}-3B matches or surpasses several 7B baselines despite its smaller model scale.

\subsubsection{Single-object Results on RefCOCO(+/g).}
As shown in \Cref{tab:refcoco_series_rst}, \modelname{}-7B achieves 85.4\%/87.8\% cIoU on RefCOCO val/testA, substantially outperforming both LIRA-8B and CoPRS-7B.
The advantage remains evident on RefCOCO+, excluding directional expressions and places greater emphasis on appearance and relational cues.
Under this setting, \modelname{}-7B obtains 78.8\%/84.0\% cIoU on val/testA.
The consistent gains across the RefCOCO series demonstrate that tracing task-relevant pathways benefits precise single-object localization under diverse referring expressions.

\subsubsection{Zero-shot Results on ReasonSeg.}
\Cref{tab:reasonseg_rst} evaluates zero-shot transfer to ReasonSeg, whose images and annotations are excluded from training and circuit discovery.
\modelname{}-7B achieves 66.7\%/66.0\% gIoU/cIoU on val and 64.9\%/60.5\% on test, outperforming VisionReasoner-7B and CoPRS-7B on their reported metrics.
\modelname{}-3B also obtains competitive results, reaching 63.2\%/61.8\% on val and 59.6\%/54.6\% on test.
These results support the transferability of task-aware circuit tracing beyond the datasets for model optimization.

\subsection{Circuit Tracing Analysis}

\subsubsection{Qualitative Analysis.}
In \Cref{fig:good_bad_sample}, the hallucinated sample exhibits a reasoning-path circuit deviating from the task-aware circuit, accompanying confused reasoning and incorrect masks.
In contrast, the correct sample follows a more closely aligned path and accurately segments the four target vehicles.
This illustrates the association between circuit alignment, reasoning quality, and spatial localization.

\begin{figure}[t]
    \centering
    \includegraphics[width=0.485\columnwidth]{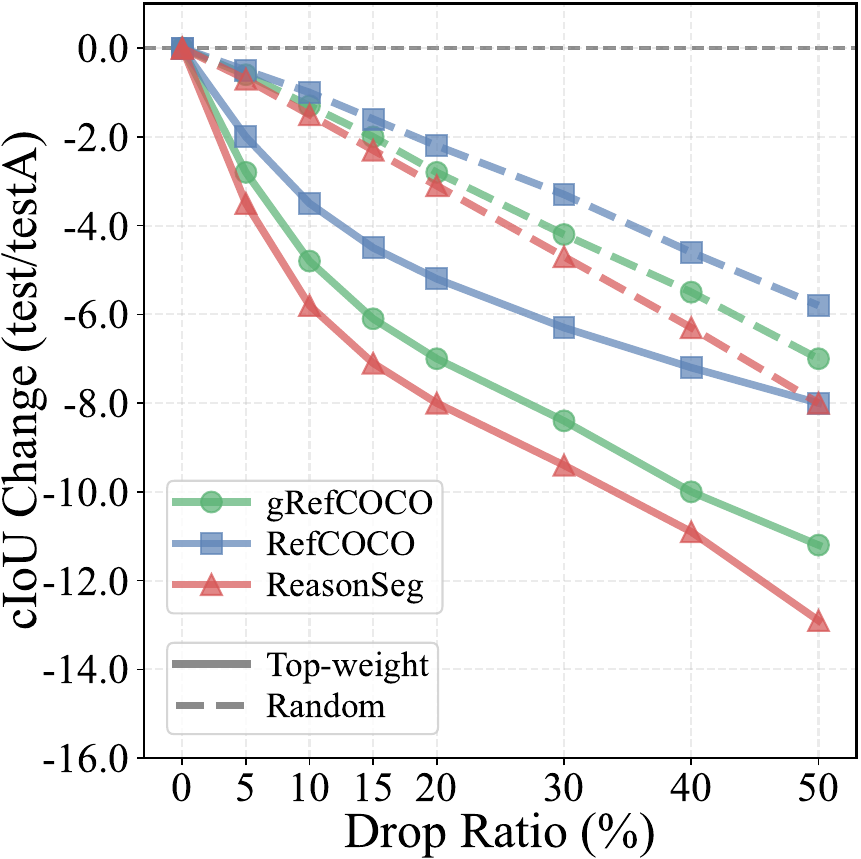}
    \hfill
    \includegraphics[width=0.485\columnwidth]{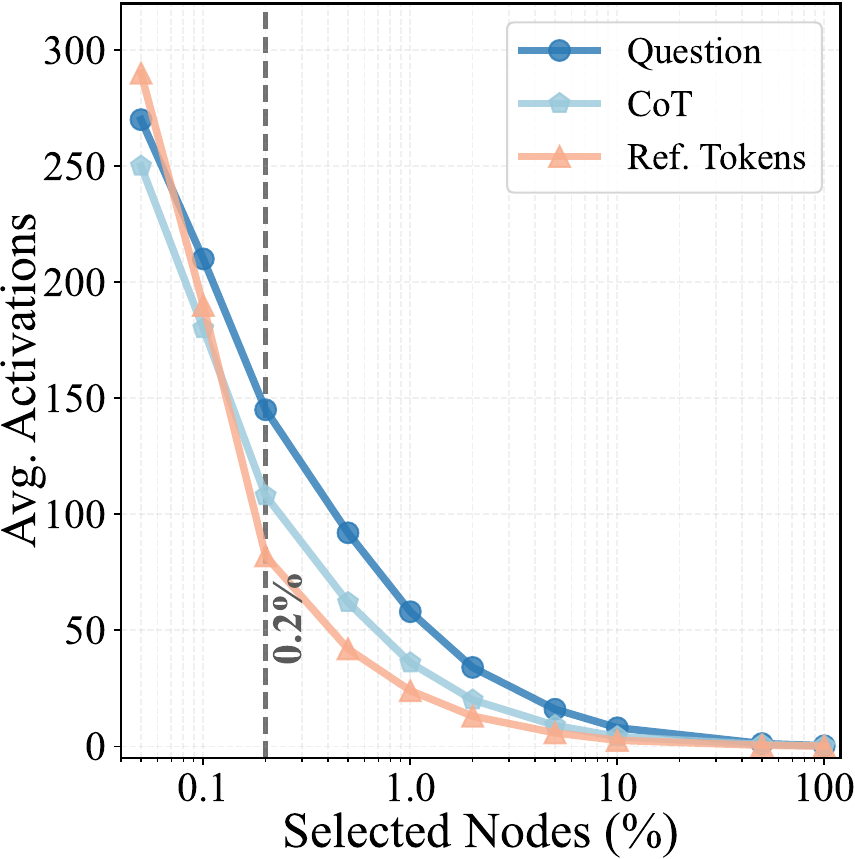}
\caption{\textit{Quantitative circuit analyses.} \textbf{Left:} At matched drop ratios, removing high-attribution edges and adjacent nodes degrades performance more than random removal. \textbf{Right:} Node-activation distributions for question, CoT, and reference tokens. Dashed line: default 0.2\% node budget.}
    \label{fig:circuit_analysis}
\end{figure}

\subsubsection{Quantitative Analysis.}
\Cref{fig:circuit_analysis} provides evidence for circuit tracing and sparsification.
Removing high-attribution edges and adjacent nodes causes steeper cIoU degradation than random perturbations at matched drop ratios across gRefCOCO, RefCOCO, and ReasonSeg, supporting their functional relevance.
Node activations for question, CoT, and reference tokens decrease rapidly as the retained-node ratio increases.
The default 0.2\% budget therefore preserves the dominant activations while filtering mostly weak features.
These analyses support the importance of high-attribution circuit components and the selected node budget.

\begin{figure}[t]
\centering
  \begin{subfigure}{0.235\textwidth}
    \centering
    \includegraphics[width=\linewidth]{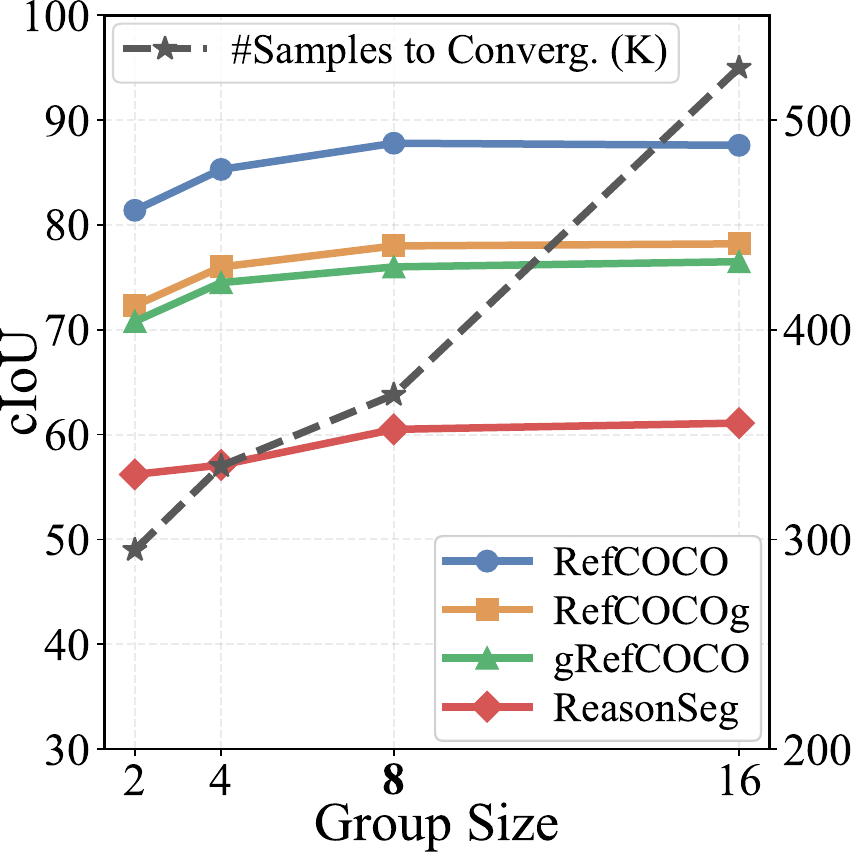}
    \caption{Effect of Group Size.}
    \label{fig:ablate_group_size}
  \end{subfigure}\hfill
  \begin{subfigure}{0.235\textwidth}
    \centering
    \includegraphics[width=\linewidth]{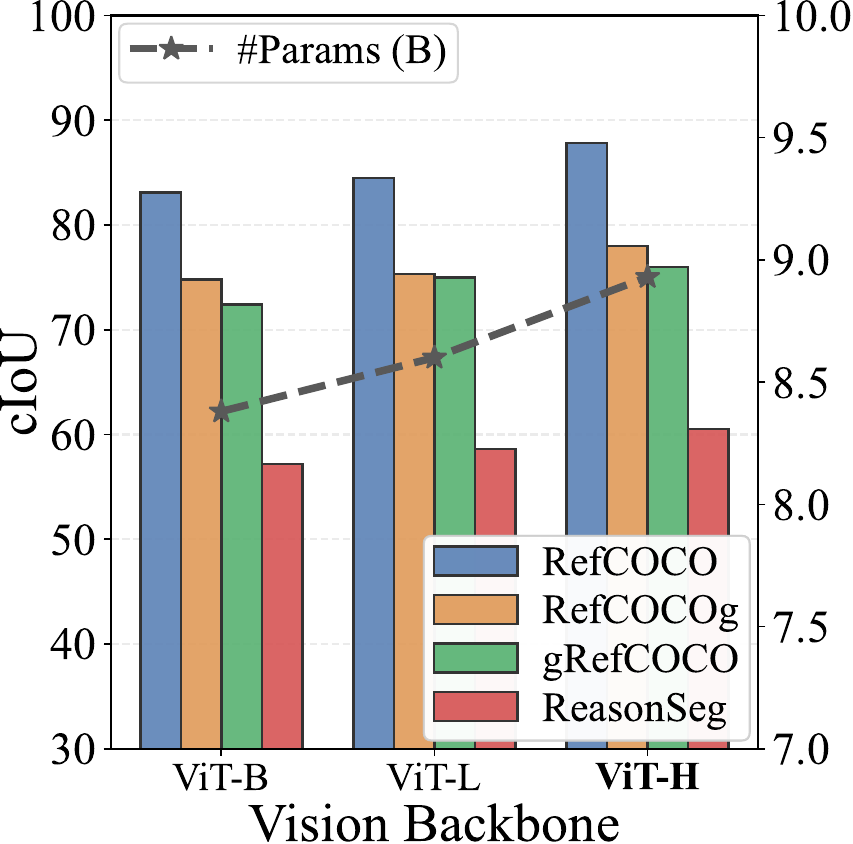}
    \caption{Effect of Vision Backbone.}
    \label{fig:ablate_vit}
  \end{subfigure}
\caption{Ablation study on RL and vision backbone settings.}

\end{figure}

\begin{table}[ht]
\setlength{\tabcolsep}{3pt}
\caption{Effect of Tracing Mechanism. Light and dark gray denote model groups and default settings, respectively.}
\label{tab:ablate_circuit}
\makebox[\columnwidth][c]{%
\resizebox{\columnwidth}{!}{%
\begin{tabular}{l c c c c c c}
\toprule
 & \multicolumn{2}{c}{gRefCOCO} & \multicolumn{2}{c}{RefCOCO} & \multicolumn{2}{c}{ReasonSeg} \\
\cmidrule(lr){2-3} \cmidrule(lr){4-5} \cmidrule(lr){6-7}
\textbf{Reward Type} & val & test & val & testA & val & test \\
\midrule

% Group 1: Spark-Seg-3B
% \rowcolor{catblue!85}
\rowcolor{gray!10}
\multicolumn{7}{l}{\textit{Spark-Seg-3B}}\\
Format Reward Only  & 65.4 & 69.5 & 78.0 & 82.1 & 58.9 & 50.6 \\
% \rowcolor{catyellow!50}
\rowcolor{gray!20}
Task-aware Circuit Tracing & 69.1 & 72.9 & 81.7 & 85.3 & 61.8 & 54.6 \\
\textit{$\Delta$ Improvement} & \textit{(+3.7)} & \textit{(+3.4)} & \textit{(+3.7)} & \textit{(+3.2)} & \textit{(+2.9)} & \textit{(+4.0)} \\

\midrule

% Group 2: Spark-Seg-7B
% \rowcolor{catblue!85}
\rowcolor{gray!10}
\multicolumn{7}{l}{\textit{Spark-Seg-7B}}\\
Format Reward Only & 66.7 & 71.0 & 81.2 & 85.0 & 58.3 & 54.9 \\
% \rowcolor{catyellow!50}
\rowcolor{gray!20}
Task-aware Circuit Tracing & 72.5 & 76.0 & 85.4 & 87.8 & 66.0 & 60.5 \\
\textit{$\Delta$ Improvement} & \textit{(+5.8)} & \textit{(+5.0)} & \textit{(+4.2)} & \textit{(+2.8)} & \textit{(+7.7)} & \textit{(+5.6)} \\

\bottomrule
\end{tabular}%
}}%

\end{table}

\subsection{Ablation Study}
\label{subsec:ablation}

\subsubsection{Sparse Circuit Settings.}
All ablations report cIoU; ``test'' denotes testA when both splits exist.
\Cref{tab:ablate_circuit} compares task-aware circuit tracing with a ``Format Reward Only'' baseline using RL solely for formatting, without internal gradient tracing.
Format-only supervision yields weaker grounding, while circuit tracing consistently improves performance, especially in challenging settings.
\modelname{}-7B gains +7.7\% cIoU on zero-shot ReasonSeg val and +5.8\% on gRefCOCO val, suggesting that decoupled textual rationales are insufficient for complex grounding.
Rewarding sparse circuits' functional contribution establishes a clearer, traceable connection between internal logic and dense perception.

\subsubsection{Reinforcement Learning Settings.}
\begin{table}[t]
\setlength{\tabcolsep}{7pt}
\caption{Effect of Training Mode. Light and dark gray denote model groups and default settings, respectively.}
\label{tab:ablate_train_mode}
\makebox[\columnwidth][c]{%
\resizebox{\columnwidth}{!}{%
\begin{tabular}{l c c c c c c}
\toprule
 & \multicolumn{2}{c}{gRefCOCO} & \multicolumn{2}{c}{RefCOCO} & \multicolumn{2}{c}{ReasonSeg} \\
\cmidrule(lr){2-3} \cmidrule(lr){4-5} \cmidrule(lr){6-7}
\textbf{Training Mode} & val & test & val & testA & val & test \\
\midrule

% Group 1: Spark-Seg-3B
% \rowcolor{catblue!85}
\rowcolor{gray!10}
\multicolumn{7}{l}{\textit{Spark-Seg-3B}}\\
RL only &53.5	&54.6	&63.1	&68.4	&47.6	&41.7 \\
Seg. Supervision Only   &63.5	&67.6	&76.3	&80.1	&57.6	&48.5 \\
% \rowcolor{catyellow!50}
\rowcolor{gray!20}
Seg. Supervision + RL & 69.1 & 72.9 & 81.7 & 85.3 & 61.8 & 54.6 \\

\midrule

% Group 2: Spark-Seg-7B
% \rowcolor{catblue!85}
\rowcolor{gray!10}
\multicolumn{7}{l}{\textit{Spark-Seg-7B}}\\
RL only &55.9	&61.5	&69.3	&71.7	&51.0	&47.1 \\
Seg. Supervision Only   &65.2	&70.0	&79.2	&83.6	&58.1	&53.5 \\
% \rowcolor{catyellow!50}
\rowcolor{gray!20}
Seg. Supervision + RL & \textbf{72.5} & \textbf{76.0} & \textbf{85.4} & \textbf{87.8} & \textbf{66.0} & \textbf{60.5} \\

\bottomrule
\end{tabular}%
}}%
\end{table}
\Cref{fig:ablate_group_size} studies the GRPO group size ($G$) to balance performance and training efficiency. Increasing $G$ from 2 to 8 improves all four benchmarks, reaching 87.8\% cIoU on RefCOCO and 60.5\% cIoU on ReasonSeg at $G=8$. Increasing $G$ to 16 yields marginal accuracy gains but sharply raises the samples required for convergence. We therefore adopt $G=8$ as the best performance-efficiency trade-off.

\subsubsection{Training Mode.}
\Cref{tab:ablate_train_mode} compares joint training with Reinforcement Learning (RL) and segmentation supervision (Seg.).
RL alone performs worst (69.3\% cIoU on \modelname{}-7B RefCOCO val): its sparse rewards lack pixel-level gradients for precise boundaries.
Conversely, pure Seg. improves localization (79.2\% cIoU) but remains suboptimal.
Our joint strategy (Seg. + RL) harmonizes both objectives, outperforming pure Seg. by +6.2\% cIoU on RefCOCO val and +7.9\% cIoU on zero-shot ReasonSeg val.
These results suggest complementary roles: dense supervision improves mask fidelity, while RL encourages traceable, task-relevant reasoning.

\subsubsection{Vision Backbone.}
\Cref{fig:ablate_vit} ablates the vision backbone size. Across all benchmarks, larger visual backbones consistently yield superior segmentation accuracy. By extracting richer, more fine-grained dense features, larger encoders provide reasoning-driven queries with higher-quality visual context during cross-attention, directly enabling more precise mask decoding and spatial localization.

\section{Conclusions}
\label{sec:conclusion}

We introduce \modelname{}, which traces task-relevant internal pathways for reasoning segmentation via sparse circuit attribution.
Sparse autoencoders decompose hidden states into sparse features, while attribution traces their contributions to reasoning and reference-token grounding.
Circuit-tracing reinforcement learning encourages task-relevant pathways beyond CoT-format supervision, jointly with segmentation losses for dense localization.
Across five benchmarks, \modelname{} matches or surpasses established methods at comparable inference cost.
Ablations, circuit interventions, and qualitative, efficiency, activation, and sparsification analyses support task-aware tracing and the discovered circuits' functional relevance, advancing segmentation performance and transparency.

\section*{Acknowledgements}
This work was supported in part by the National Natural Science Foundation of China under Grant Nos. 62536003, 62606126, and 62521006; by the Guangdong Provincial Key Laboratory of Artificial General Intelligence and Large Models (Grant No. 2026B1212010005); and by the project of Pengcheng Laboratory (PCL2025A14).

\bibliography{aaai2027}

\appendix

\section{Appendix: Additional Analysis}
\subsection{Efficiency}
\subsubsection{During Inference}
As detailed in \Cref{tab:appendix_infer_efficiency}, we evaluate the inference efficiency of \modelname{} against baselines on the ReasonSeg benchmark. The results demonstrate that \modelname{} achieves superior segmentation performance (e.g., reaching 60.5 test cIoU for the 7B model) while maintaining comparable parameter counts and inference GFLOPs to existing models such as CoPRS. \par

Importantly, the inference computational cost (GFLOPs) is overwhelmingly dominated by the autoregressive generation of the reasoning process. Since our sparse circuit tracing is highly lightweight, \modelname{} shares this fundamental computational footprint with the baselines. Consequently, the minor GFLOP differences between \modelname{} and the baseline methods stem primarily from natural variations in generated sequence lengths rather than architectural inefficiencies.
\begin{table}[h]
\centering
\setlength{\tabcolsep}{3.3pt}
\caption{Efficiency and performance comparison during inference on ReasonSeg.}
\label{tab:appendix_infer_efficiency}
\makebox[\columnwidth][c]{%
\resizebox{\columnwidth}{!}{%
\begin{tabular}{l c c c c}
\toprule
Method & \#Params(B) & GFLOPs (Inf.) & val cIoU & test cIoU \\
\midrule

% \rowcolor{catblue!85}
\rowcolor{gray!10}
\multicolumn{5}{l}{\textit{3B Models}}\\
Seg-R1-3B~\citep{seg-r1_2025} & 3.97 & 9096.69 & 56.2 & 46.6 \\
Seg-Zero-3B~\citep{segzero_2025} & 3.97 & -- & 53.1 & 48.6 \\
CoPRS-3B~\citep{CoPRS_2026} & 4.39 & 9551.52 & 60.6 & 52.7 \\
% \rowcolor{catyellow!50}
\rowcolor{gray!20}
\modelname{}-3B & 4.44 & 9654.35 & \textbf{61.8} & \textbf{54.6} \\
\midrule

% \rowcolor{catblue!85}
\rowcolor{gray!10}
\multicolumn{5}{l}{\textit{7B Models}}\\
Seg-R1-7B~\citep{seg-r1_2025} & 8.51 & 20198.96 & 41.2 & 53.7 \\
Seg-Zero-7B~\citep{segzero_2025} & 8.51 & 21816.71 & 62.0 & 52.0 \\
CoPRS-7B~\citep{CoPRS_2026} & 8.93 & 22283.68 & 64.5 & 55.1 \\
% \rowcolor{catyellow!50}
\rowcolor{gray!20}
\modelname{}-7B & 8.98 & 22135.63 &\textbf{66.0} &\textbf{60.5} \\

\bottomrule
\end{tabular}%
}}
\end{table}

\subsubsection{During Training}

As detailed in \Cref{tab:appendix_training_time}, the vast majority of the computational time is consumed by the final unified optimization stage (RL + Seg. Super., which utilizes GRPO). Because recent explicit reasoning baselines similarly require extensive reinforcement learning or segmentation tuning, \modelname{} does not introduce a significant training overhead compared to existing paradigms. Furthermore, it is important to note that the Circuit Discovery phase is highly lightweight and does not constitute traditional training. It purely traces gradients and feature activations to map the internal reasoning pathways without updating any foundational model parameters.
\begin{table}[h]
\centering
\setlength{\tabcolsep}{4pt}
\caption{Training time across different optimization stages on gRefCOCO.}
\label{tab:appendix_training_time}
\makebox[\columnwidth][c]{%
\resizebox{\columnwidth}{!}{%
\begin{tabular}{l c c c}
\toprule
Method & SAE Training & Circuit Discovery & RL + Seg. Super. \\
\midrule
\modelname{}-3B & $\sim$4h & $\sim$2h & $\sim$2d 20h \\
\modelname{}-7B & $\sim$7h & $\sim$3h & $\sim$4d 12h \\
\bottomrule
\end{tabular}%
}}
\end{table}

\subsection{Choice of Layer Indices}
\textbf{Intuitively}, the early layers of the MLLM primarily focus on processing and aligning basic visual and textual tokens, rather than executing complex logic. Therefore, our Progressive mode deliberately starts sampling from the middle layers and becomes denser towards the end of the network, aiming to capture the stages where high-level reasoning and spatial grounding predominantly occur. \textbf{Empirically}, as demonstrated in \Cref{tab:appendix_ablate_layerID}, this Progressive strategy yields better performance than a strictly Uniform selection across the benchmarks. Nevertheless, the performance differences between the two modes are relatively small. This minor gap indicates that while emphasizing the later reasoning layers is beneficial, \modelname{} maintains a strong degree of stability and is not overly sensitive to the exact layer indices chosen for circuit discovery.

\begin{table}[h]
\centering
\setlength{\tabcolsep}{5pt}
\caption{Ablation on layer selection for \modelname{}-7B (0-27 layers).}
\label{tab:appendix_ablate_layerID}
\makebox[\columnwidth][c]{%
\resizebox{\columnwidth}{!}{%
\begin{tabular}{l c cc cc}
\toprule
\multirow{2}{*}{Mode} & \multirow{2}{*}{Layer Indices} & \multicolumn{2}{c}{gRefCOCO} & \multicolumn{2}{c}{RefCOCO} \\
\cmidrule(lr){3-4} \cmidrule(l){5-6}
& & val & test & val & testA \\
\midrule
Uniform & (1, 6, 11, 16, 21, 26) &72.3 &74.5 &85.1 &86.3 \\
Progressive & (7, 13, 17, 21, 24, 26)  &\textbf{72.5} &\textbf{76.0} &\textbf{85.4} &\textbf{87.8}\\
\bottomrule
\end{tabular}%
}}
\end{table}

\section{Appendix: GRPO Theory and Related Work}
Recently, Reinforcement Learning (RL) has emerged as a powerful paradigm for enhancing the reasoning capabilities of Large Language Models (LLMs). By formulating the token generation process as a Markov Decision Process (MDP), RL algorithms train models to maximize the expected return of generated reasoning paths, thereby steering the optimization toward more structured and coherent trajectories. Proximal Policy Optimization (PPO)~\citep{ppo} and its recent variant, Group Relative Policy Optimization (GRPO)~\citep{grpo_2024, deepseek-r1_2025}, are currently among the most widely adopted algorithms in this domain.

\subsection{PPO Preliminaries}
PPO is a prominent actor-critic RL algorithm that optimizes LLMs by maximizing a clipped surrogate objective:
\begin{equation}
\resizebox{1\hsize}{!}{$
\begin{aligned}
\Lppo &= \mathbb{E}\left[q \sim P(Q), o \sim \pi_{{\bm \theta}_{\text{old}}}(O|q)\right]\\& \frac{1}{|o|} \sum_{t=1}^{ |o|} \min \left[ \frac{\pi_{{\bm \theta}}(o_t|q, {\bm o}_{<t})}{\pi_{{{\bm \theta}}_{\text{old}}}(o_t|q, {\bm o}_{<t})} A_t, \text{clip} \left( \frac{\pi_{{\bm \theta}}(o_t|q, {\bm o}_{<t})}{\pi_{{{\bm \theta}}_{\text{old}}}(o_t|q, {\bm o}_{<t})}, 1 - \varepsilon, 1 + \varepsilon \right) A_t \right]
\end{aligned}$}
\end{equation}\noindent\ignorespaces
where~$\pi_{\bm \theta}$ and~$\pi_{{\bm \theta}_{old}}$ denote the current and old policy models, respectively. Here,~$q$ and~$o$ represent the input question and the corresponding output sampled from the old policy~$\pi_{{\bm \theta}_{old}}$. To ensure training stability, a hyper-parameter~$\varepsilon$ is utilized to clip the probability ratio. The advantage estimation~$A_t$ is typically computed via Generalized Advantage Estimation (GAE), which relies on step-wise rewards~$\{r_{\geq t}\}$ and a value function~$V_{\psi}$. The value function~$V_{\psi}$ is approximated by a learnable critic network, which is often of the same parameter scale as the policy model itself. To prevent the policy from over-optimizing against the reward model, PPO incorporates a per-token Kullback-Leibler (KL) penalty, modifying the step-wise reward as follows:
\begin{equation}
r_t = r_{\varphi}(q, {\bm o}_{\leq t}) - \beta \log \frac{\pi_{\bm \theta}(o_t | q, {\bm o}_{<t})}{\pi_{\text{ref}}(o_t | q, {\bm o}_{<t})}
\end{equation}\noindent\ignorespaces
where~$r_{\varphi}$ represents the scalar score from the reward model,~$\pi_{\text{ref}}$ is the reference model (typically the initial policy model), and~$\beta$ controls the strength of the KL penalty. A major drawback of PPO is the necessity to simultaneously train and perform inference on both the policy and critic models. This roughly doubles the memory footprint and imposes substantial computational overhead, especially for large-scale LLMs.

\subsection{GRPO Objective}
To alleviate the computational burden of PPO while maintaining training stability, Group Relative Policy Optimization (GRPO) eliminates the need for a separate critic model. Instead of relying on a learned value function, GRPO estimates the advantage by normalizing the rewards across a group of outputs sampled for the same input. Specifically, for each question~$q$, GRPO samples a group of outputs~$\{o_1, o_2, \cdots, o_{\scriptscriptstyle G}\}$ from the old policy~$\pi_{{\bm \theta}_{\text{old}}}$. The policy model is then optimized by maximizing the following objective:
\begin{equation}
\resizebox{1.0\linewidth}{!}{$
\begin{aligned}
\Lgrpo &= \mathbb{E}\left[q \sim P(Q), \{o_i\}_{i=1}^G \sim \pi_{{\bm\theta}_{\text{old}}}(O|q)\right]\\ &
\frac{1}{G} \sum_{i=1}^G \min \left[ \frac{\pi_{\bm \theta}(o_{i}|q)}{\pi_{{\bm\theta}_{\text{old}}}(o_{i}|q)} \hat{A}_{i}, \text{clip} \left( \frac{\pi_{\bm\theta}(o_{i}|q)}{\pi_{{\bm\theta}_{\text{old}}}(o_{i}|q)}, 1 - \varepsilon, 1 + \varepsilon \right) \hat{A}_{i} \right] - \beta \mathbb{D}_{\text{\scriptsize \textsc{kl}}} \left[ \pi_{\bm\theta} \| \pi_{\text{ref}} \right]
\end{aligned}$}
\end{equation}\noindent\ignorespaces
where~$\varepsilon$ and~$\beta$ act as the clipping threshold and the KL penalty coefficient, respectively. The advantage~$\hat{A}_{i}$ is derived directly from the relative rewards within the sampled group. Given the rewards $\{r_1, r_2, \cdots, r_G\}$ assigned by the reward model to the corresponding outputs, the advantage for the~$i$-th output is computed via the normalized reward:~$\hat{A}_{i} = \tilde{r}_i = \frac{r_i - \text{mean}(\bm{r})}{\text{std}(\bm{r})}$, where~$\bm{r}$ is the vector of the~$G$ rewards. Furthermore, rather than adding a KL penalty to the token-level reward, GRPO incorporates the KL divergence between the current policy~$\pi_{\bm\theta}$ and the reference policy~$\pi_{\text{ref}}$ directly into the overall loss function. This simplifies the advantage calculation. The KL divergence is efficiently approximated using the following unbiased estimator:
\begin{equation}
\mathbb{D}_{\text{\scriptsize \textsc{kl}}} \left[
,\pi_{\bm\theta} \,\|\, \pi_{\text{ref}} \,\right] = \frac{\pi_{\text{ref}}(o_{i}|q)}{\pi_{\bm\theta}(o_{i}|q)} - \log \frac{\pi_{\text{ref}}(o_{i}|q)}{\pi_{\bm\theta}(o_{i}|q)} - 1
\end{equation}\noindent\ignorespaces

\subsection{Additional Related Work}
\noindent\textbf{GRPO-Guided Reinforcement Learning.}
Group Relative Policy Optimization (GRPO)~\citep{grpo_2024} effectively mitigates reward hacking in RLHF~\citep{rlhf} by penalizing deviations from a reference policy. However, its reliance on a static reference inherently restricts adaptability during training. To address this, Dynamic Advantage-based Policy Optimization (DAPO)~\citep{dapo} introduces a moving trust region that dynamically updates the reference policy via an exponential moving average, fostering more stable and continuous long-term improvements. Furthermore, the original GRPO operates at the token level, which can be computationally prohibitive and susceptible to training instabilities. To overcome this bottleneck, Group Sequence Policy Optimization (GSPO)~\citep{gspo} shifts the optimization granularity to the sequence level. By formulating a sequence-level importance ratio and advantage, GSPO substantially reduces computational overhead and enhances training stability, proving particularly beneficial for scaling to massive models.

\label{subsec:appendix_relatedwork}
\noindent\textbf{Multimodal Chain-of-Thought.}
Multimodal Chain-of-Thought (MCoT)~\citep{MCoT_Survey_2025} reasoning has garnered substantial attention for enhancing the cognitive capabilities of Multimodal Large Language Models (MLLMs). Early frameworks, such as Multimodal-CoT~\citep{MultimodalCoT_2023}, established the foundational paradigm of generating intermediate rationales prior to predicting the final answer. MC-CoT~\citep{mc-cot} subsequently refined this approach by incorporating word-level majority voting during training to elevate rationale quality. Nevertheless, the heavy reliance on meticulously annotated, high-quality MCoT training data remains a critical bottleneck for scaling these traditional methods. Recently, the remarkable success of DeepSeek-R1~\citep{deepseek-r1_2025} demonstrated that LLM reasoning capabilities can be dramatically enhanced through autonomous exploration driven by GRPO, effectively bypassing the need for expensive CoT annotations. Inspired by this breakthrough, a surge of recent works has extended GRPO to the multimodal domain. For instance, Vision-R1~\citep{vision-r1_2025} bridges existing MLLMs with DeepSeek-R1 to synthesize and filter high-quality multimodal cold-start data, subsequently applying GRPO to unlock advanced inference capabilities. Similarly, Perception-R1~\citep{perception-r1} investigates the impact of RL on diverse perception tasks, introducing optimized reward modeling to facilitate perception-oriented policy learning. Expanding beyond static images, Chain-of-Shot~\citep{chain-of-shot_2025} adapts the GRPO strategy to the video domain, optimizing dynamic frame sampling policies via binary video summaries.

\section{Appendix: Additional Details}

Following the data construction pipeline of 3DThinker, we construct the reasoning data through generation, cleaning, and filtering. We query the Gemini API using the model identifier \texttt{gemini-3-pro-preview}. Given an image and its referring expression, the prompt instructs the model to identify the referred object or objects, explain the visual attributes, relations, or functional cues supporting the prediction, and generate a concise CoT followed by the required reference tokens.

We first remove malformed responses and outputs that violate the required CoT and reference-token format. We then filter samples with mismatched target counts, repeated or irrelevant descriptions, hallucinated entities, or reasoning inconsistent with the annotated referents. A final consistency check verifies the alignment among the input image, referring expression, generated rationale, and target annotation.

From the retained candidates, we collect 2,000 image-reasoning pairs, including single-object samples from RefCOCO, RefCOCO+, and RefCOCOg and multi-object samples from gRefCOCO. These reasoning annotations are used only to discover the task-aware circuit and are not used as CoT supervision. ReasonSeg images and annotations are excluded from this construction process.

We provide the code and scripts for SAE training, task-aware circuit discovery, and circuit visualization. The implementation and configurations for unified training are adapted from CoPRS~\citep{CoPRS_2026}. All code, scripts, configurations, and logs will be made publicly available upon acceptance.

\section{Appendix: Limitations and Future Work}

\noindent\textbf{Fixed Slot Capacity.}
The current implementation uses a fixed maximum of six reference slots. When fewer targets are present, unmatched slots are suppressed by confidence supervision. Expressions referring to more than six distinct instances exceed the current capacity and are treated as missed detections. Ambiguous object counts are also resolved only through slot confidence, which may be unreliable in crowded or heavily occluded scenes. Future work will investigate adaptive slot allocation and iterative set prediction so that the output capacity can grow with the inferred target count.

\noindent\textbf{Scope of Circuit Interpretation.}
Our intervention results show that high-attribution circuit components have stronger functional relevance than random components, but they do not establish that the discovered circuit is the complete or unique causal mechanism for mask prediction. Removing nodes and edges may also disturb general representations, and not every SAE feature admits a stable human-readable interpretation. Future work will incorporate activation patching, counterfactual circuit editing, and magnitude- and layer-matched perturbations, together with semantic labeling and cross-sample consistency tests for SAE features.

\noindent\textbf{Circuit and Data Dependence.}
The task-aware circuit is shared across samples, although each image-query pair activates a sample-specific sub-path. It is discovered from 2,000 filtered rationales generated by a single external model using RefCOCO-series and gRefCOCO training data. The resulting circuit may therefore inherit generator-specific or dataset-specific biases and may not cover all reasoning types. Future work will study circuits constructed from multiple generators, self-generated rationales, broader reasoning data, and conditional circuit banks that adapt to different reasoning categories.

\noindent\textbf{Efficiency and Configuration.}
\modelname{} maintains comparable inference computation, but the full pipeline introduces additional SAE pretraining, circuit discovery, and GRPO group sampling. The current method also relies on selected MLLM layers and fixed node and edge budgets. Although the reported sensitivity analyses support the chosen settings, their transfer to other backbones and tasks remains to be examined. Future work will explore lighter shared SAEs, automatic layer and budget selection, and distillation of circuit-tracing rewards into a more compact training pipeline.

% 延续正文的编号，这里需要修改
\setcounter{equation}{20}
\setcounter{figure}{4}
\setcounter{table}{4}

\end{document}